\documentclass[journal, letterpaper]{IEEEtran}

\usepackage{amsmath,amssymb,amsfonts}
\usepackage{amsthm}
\usepackage{bm}
\usepackage{mathrsfs}
\usepackage{authblk}
\usepackage{algorithm}
\usepackage{algpseudocode}
\usepackage{graphicx}
\usepackage[table,dvipsnames]{xcolor}
\usepackage{booktabs}
\usepackage{multirow}
\usepackage{array}
\usepackage{pifont}
\usepackage{adjustbox}
\usepackage[caption=false,font=footnotesize]{subfig}

\usepackage{bbding}

\usepackage[numbers,sort&compress]{natbib}
\usepackage{url}
\usepackage{hyperref}

\hypersetup{
    colorlinks=true,
    linkcolor=blue,
    citecolor=blue,
    urlcolor=blue
}

\definecolor{tableheader}{RGB}{231,235,241}
\definecolor{tableours}{RGB}{226,239,226}
\definecolor{tablegray}{RGB}{237,237,237}
\definecolor{tableline}{RGB}{155,155,155}
\definecolor{checkgreen}{RGB}{0,166,81}
\definecolor{crossred}{RGB}{227,39,39}

\newcommand{\method}{Bi-SSD}

\newcommand{\cmark}{\textcolor{checkgreen}{\ding{51}}}
\newcommand{\xmark}{\textcolor{crossred}{\ding{55}}}

\newtheorem{theorem}{Theorem}

\begin{document}

\title{Beyond the Drafting Boundary:\\
Bi-Grained Self-Speculative Decoding via Verifier-Aligned Draft Subnets}

\author[1]{Xinxin Zhang}
\author[2]{Pu Zhao}
\author[1]{Cheng Ji}
\author[1]{Chao Wu\textsuperscript{\Envelope}}

\affil[1]{Nanjing University of Science and Technology}
\affil[2]{Northeastern University}

\affil[ ]{\Envelope ~ Corresponding Author}

\maketitle

\begin{abstract}
With the widespread deployment of large language models (LLMs) in long-sequence generation, the core optimization objective is shifting from solely improving model quality to balancing generation performance with autoregressive decoding efficiency. Existing self-speculative decoding methods address this challenge by reusing the target model as its own drafter; however, most designs rely on coarse-grained depth or module shortcuts, leaving substantial fine-grained computational redundancy on the draft side underutilized. To this end, we propose  training-free bi-grained self-speculative decoding(Bi-SSD), a framework that achieves fine-grained optimization of draft-side computation by searching for verifier-aligned draft subnets within the unchanged target model. Specifically, we first perform analysis at both the block level and the MLP channel level to evaluate their impact on verifier acceptance rate and actual inference latency, based on which we construct draft subnets. Bi-SSD then jointly searches and materializes candidate draft subnets, determines whether to enable compensation based on validation set performance, and selects effective subnets according to the actual acceptance rate and inference speed observed during draft–verification processes. Finally, we introduce probe aware dynamic routing (PADR), which adaptively selects among candidate dynamic draft subnets, and integrates it with exact batched verification to improve inference throughput while preserving the output distribution of the target model. Experimental results demonstrate that Bi-SSD effectively reduces redundant computation on the draft side and improves practical inference throughput, achieving exact verification with the full target model without requiring additional training or introducing an independent draft model.
\end{abstract}

\section{Introduction}
Widely deployed LLMs \cite{brown2020language,touvron2023llama,shi2026tracerouter,shi2026tracerouter++,shi2026evaluating,shi2026correct,dou2026superai} make speculative decoding \cite{leviathan2023specdec,chen2023specsampling} a standard tool for latency-sensitive service; it generalises blockwise parallel decoding \cite{stern2018blockwise} and now spans a broad family \cite{xia2024survey}. Recent work shifts from independent drafters to self-speculative decoding (SSD) \cite{zhang2024draftverify,elhoushi2024layerskip,xia2025swift,liu2024kangaroo,cha2026knapspec,chen2025clasp}, which reuses an internal path of the target model to propose tokens for parallel verification by the unchanged full model. These methods shorten that path almost exclusively in depth \cite{zhang2024draftverify,elhoushi2024layerskip,xia2025swift,liu2024kangaroo,cha2026knapspec}, leaving the width of retained blocks untouched, so intra-layer redundancy survives in every layer the drafter still executes. The same per-token cost limits vision pipelines that call an LLM decoder inside captioning, grounding, or embodied loops, where decode latency rather than prefill dominates the response.

\begin{figure}[t]
\centering
\includegraphics[width=\columnwidth]{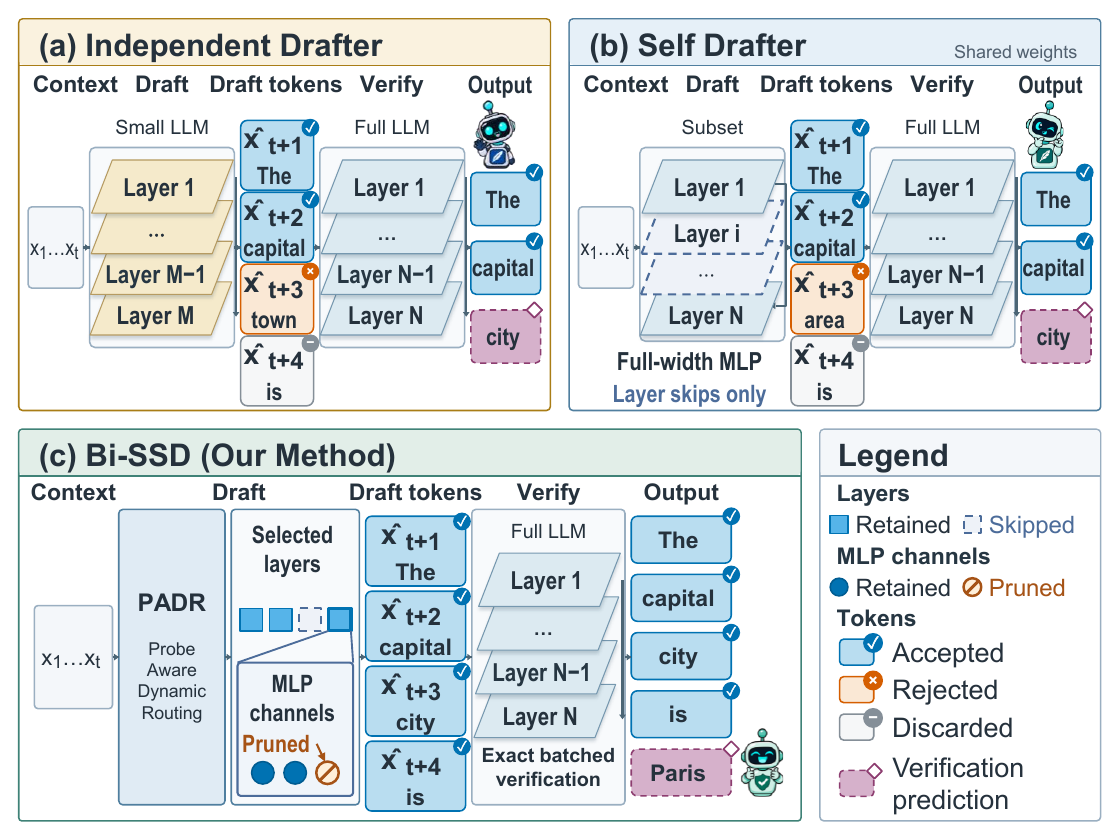}
\caption{\textbf{Motivation for \method.} Depth-only self-drafting shortens the proposal path but keeps retained blocks at full width. \method\ instead uses a dynamic routing subnet under exact full-model verification.}
\label{fig:motivation}
\end{figure}

Drafters are built in one of two ways. The first trains or compresses a separate model through distillation \cite{gu2024minillm}, auxiliary heads \cite{cai2024medusa,li2024eagle,li2024eagle2,ankner2024hydra}, retrieval \cite{he2024rest,zhao2024ouroboros}, or standalone pruning \cite{frantar2023sparsegpt,sun2024wanda,ma2023llmpruner,ashkboos2024slicegpt}; such a drafter is optimised as an independent predictor, whereas throughput in draft--verify decoding depends on whether the \emph{unchanged} target accepts its proposals \cite{leviathan2023specdec,chen2023specsampling}, not on its standalone quality. The second reuses the target model itself through early exiting \cite{elhoushi2024layerskip,schuster2022calm}, layer skipping \cite{zhang2024draftverify}, or adaptive layer selection \cite{xia2025swift,liu2024kangaroo,cha2026knapspec,metel2024admg,fu2024lookahead}. Compatibility improves, yet the proposal path is again reduced only in depth: as Figure~\ref{fig:motivation} shows, retained blocks stay full-width, which is where most draft-side arithmetic remains.

Closing this gap is not a matter of pruning harder. A draft subnet never produces the final text, so the quantity governing speedup is the rate at which the verifier accepts its proposals, not output quality; criteria borrowed from compression \cite{frantar2023sparsegpt,sun2024wanda,ma2023llmpruner} optimise the wrong objective. Skipping a block also changes the activation statistics of the blocks that remain, so which channels are redundant depends on which layers were dropped, and depth and width must be decided jointly rather than in sequence. Finally, no single subnet suits both easy and hard prompts---a conservative one forgoes speedup the verifier would have allowed, an aggressive one burns rounds it would not---and a training-free method cannot resolve this by retraining one subnet per regime.

\method\ addresses the three in turn: it ranks removable computation by measured acceptance, jointly searches skipped layers, retained MLP widths, draft horizons and an optional compensation term while physically materialising every candidate, and routes online among the validated survivors. Only the proposal path changes, so the output distribution is preserved and no drafter is trained, stored, or shipped. Our contributions are:

\begin{table*}[t!]
\centering
\small
\setlength{\tabcolsep}{4.6pt}

\arrayrulecolor{tableline}
\renewcommand{\arraystretch}{1.07}
\resizebox{\textwidth}{!}{%
\begin{tabular}{lcccccc}
\toprule
\rowcolor{tablegray}
Methods & Training-Free & \shortstack{MLP-Width\\Aware} & \shortstack{Adaptive\\Search} & \shortstack{Context-Length\\Aware} & \shortstack{Self-\\Spec.} & Search Strategy \\
\midrule
ADMG \cite{metel2024admg} & \cmark & \xmark & \cmark & \xmark & \xmark & Rule-based pruning \\
Kangaroo \cite{liu2024kangaroo} & \xmark & \xmark & \cmark & \xmark & \cmark & Fixed sub-network \\
Lookahead \cite{fu2024lookahead} & \cmark & \xmark & \cmark & \cmark & \xmark & Lookahead search \\
Draft \& Verify \cite{zhang2024draftverify} & \cmark & \xmark & \xmark & \xmark & \cmark & Bayesian optimization \\
SWIFT \cite{xia2025swift} & \cmark & \xmark & \cmark & \cmark & \cmark & Random search + Bayesian optimization \\
KnapSpec \cite{cha2026knapspec} & \cmark & \xmark & \cmark & \cmark & \cmark & Knapsack optimization \\
CLaSp \cite{chen2025clasp} & \cmark & \xmark & \cmark & \cmark & \cmark & In-context DP layer selection \\
LayerSkip \cite{elhoushi2024layerskip} & \xmark & \xmark & \xmark & \xmark & \cmark & Fixed early-exit layer \\
\rowcolor{tablegray}
\textbf{\method\ (Ours)} & \cmark & \cmark & \cmark & \cmark & \cmark & \textbf{Evolutionary joint search} \\
\bottomrule
\end{tabular}}
\caption{\textbf{Comparison with representative decoding baselines.} Prior layer-skipping methods execute retained modules at full width; \method\ adds structured MLP-width pruning inside the retained draft path. ``Self-Spec.'' denotes self-speculative decoding, i.e. the drafter is a sub-path of the target model.}
\label{tab:method_compare}
\arrayrulecolor{black}
\end{table*}

\begin{itemize}
    \item Bi-SSD, a training-free framework that builds verifier-aligned draft subnets through joint layer skipping and MLP-channel pruning.

    \item A verifier-aware offline-to-online strategy that combines profile-guided evolutionary search with probe-aware dynamic routing under exact full-model verification.

    \item Extensive experiments on summarisation and reasoning benchmarks show that Bi-SSD improves practical inference throughput without additional training or an independent drafter.

\end{itemize}

\section{Related Work}

\noindent\textbf{Speculative decoding.}
Speculative decoding \cite{leviathan2023specdec,chen2023specsampling} drafts several tokens on a cheaper path and verifies them in parallel; it is the learned counterpart of blockwise parallel decoding \cite{stern2018blockwise}, and the design space is surveyed in \cite{xia2024survey}.
Proposals come from a trained drafter \cite{miao2024specinfer}, extra decoding heads \cite{cai2024medusa,li2024eagle,li2024eagle2,ankner2024hydra}, retrieval over the prompt or an external datastore \cite{he2024rest,zhao2024ouroboros}, or a cascade of models \cite{kim2023biglittle,chen2024cascade}, and the acceptance rule itself has been generalised through optimal transport \cite{sun2023spectr}.
All of these presume a drafter that may be trained, stored, or swapped at serving time, which our setting forbids.

\noindent\textbf{Self-speculative decoding.}
SSD instead reuses the target model itself, through early exiting \cite{elhoushi2024layerskip,schuster2022calm}, layer skipping \cite{zhang2024draftverify,shi2025fashionpose,liu2024kangaroo,chen2025clasp}, or partial-model execution; Draft \& Verify~\cite{zhang2024draftverify} is the canonical example and LayerSkip~\cite{elhoushi2024layerskip} adds an early-exit training objective.
Dynamic early exiting was first studied in encoders \cite{xin2020deebert} and later recovered for decoders as batched skip decoding \cite{corro2023skipdecode}, while ShortGPT~\cite{men2024shortgpt} shows that a measurable fraction of deep blocks can be dropped with little change to the representation; we reuse that observation only as a safety prior (\S\ref{sec:profiling}).
These results establish that depth is redundant, and they also delimit the frontier: every retained block is still executed at full width.

\noindent\textbf{Adaptive draft routing and selection.}
Recent studies adapt the draft path, the skipped layers, or the draft horizon to the input~\cite{xia2025swift,cha2026knapspec,metel2024admg,xie2026no,li2026moving,fu2024lookahead,shi2026orthoeraser}: SWIFT searches layer-skipping configurations, and KnapSpec casts selection as a hardware-aware knapsack problem.
Table~\ref{tab:method_compare} positions \method\ against these and against auxiliary-drafter methods.
Closest to us are controllers that revise the drafting policy while serving, either by updating the drafter from observed requests \cite{liu2024online} or by stopping the draft once expected acceptance falls \cite{huang2024specdec,zarch2025del}.
Their search spaces remain dominated by coarse-grained layer selection, and they neither optimize retained-layer width nor route among verifier-validated subnets built from narrowed blocks.

\noindent\textbf{Width reduction and compression.}
Removing channels rather than layers is studied mainly for compression: sparsity \cite{han2015learning,frantar2023sparsegpt,sun2024wanda}, structured channel and head pruning \cite{ma2023llmpruner,an2024fluctuation}, slice-based decomposition \cite{ashkboos2024slicegpt,xia2024sheared}, and post-training quantization \cite{frantar2023gptq,xiao2023smoothquant,lin2024awq}, on top of system-level work such as paged attention and IO-aware kernels \cite{kwon2023vllm,dao2022flashattention}.
All of it defines \emph{how} a module is compressed against a reconstruction or perplexity criterion, not \emph{which} computation a verifier will still accept.
\method\ fixes the storage format---every draft weight stays in FP16---and searches the structural axis, so the two are orthogonal and the gains of \S\ref{sec:ablation} are attributable to \emph{which} computation remains rather than to \emph{how} it is stored.

\section{Method}
\subsection{Overall Framework}
\method\ keeps the target model intact and narrows only the path that proposes tokens (Figure~\ref{fig:pipeline}). Construction has three stages, all offline: profiling locates draft-side computation that can be removed with little risk to verification, using layer influence, measured hardware latency, and MLP-channel sensitivity; a joint search decides, per candidate, which layers to skip, how far to narrow retained MLPs, how many tokens to draft, and whether to apply compensation, materialising every candidate so that the search scores real speed rather than masked sparsity; validation then measures the survivors under the inference-time draft--verify loop. The validated pool is consumed by probe-aware dynamic routing (PADR), the only component that runs online, which selects among a safe, a medium, and an aggressive subnet from verifier feedback.

\paragraph{What is offline and what is online.}
We use the two terms in one fixed sense.
\emph{Offline} is everything that happens once, before any request: profiling on $\mathcal{D}_{\mathrm{cal}}$, the evolutionary search, materialisation, and validation on $\mathcal{D}_{\mathrm{val}}$.
Its cost is paid once per (model, hardware) pair, is measured in GPU-hours, and never appears on the decoding critical path; its product is a serialized artifact holding the subnet specifications, the sliced MLP weights, the compensation scale table, and the routing thresholds.
\emph{Online} is everything per request: the PADR controller plus the narrowed draft and exact verification passes, which with cache handling make up the wall-clock time of a served request.
Only three objects cross the boundary---the validated pool, the compensation table, and the fixed thresholds---so online decoding performs no search, no channel scoring, and no weight modification.

The pool is also cheap in memory: because a draft subnet slices the weights the verifier already holds instead of copying them, the artifact stores one channel index map and one scale table per retained layer, so a pool of three subnets costs megabytes rather than a second checkpoint.

Accordingly, \S\ref{sec:profiling} and \S\ref{sec:search} are entirely offline, while \S\ref{sec:padr} covers offline validation and then the online controller.

PADR starts from a medium route and switches only between verification rounds; throughout, the full model is untouched, so every committed token and cache entry comes from the exact verifier and the output distribution is preserved.
This is the sense in which \method\ is training-free: no gradient update, no task labels, no change to target weights.
The only step that consumes statistics is the optional compensation term, a closed-form per-layer scalar fitted on unlabeled calibration prompts; it is a post-hoc correction to the draft path, not model training, and \S\ref{sec:ablation} treats it as a validation-selected option.

\subsection{Training-Free Profiling}\label{sec:profiling}
\begin{figure*}[htbp]
\centering
\includegraphics[width=1\textwidth]{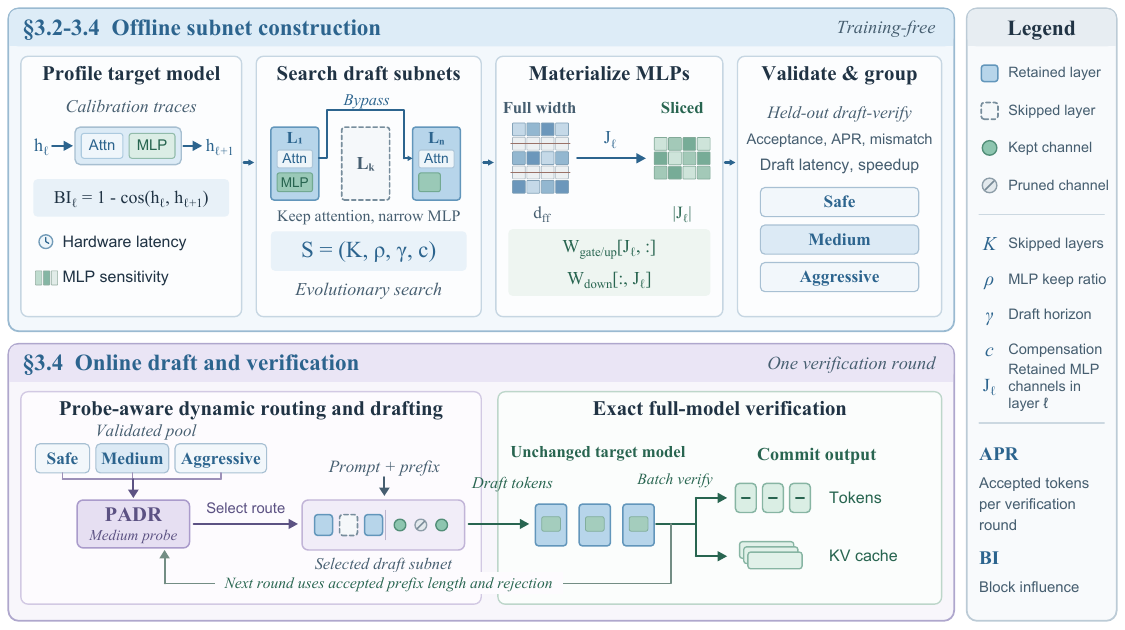}
\caption{\textbf{\method\ overview.} The offline stage profiles block influence, hardware latency and MLP sensitivity, then searches for proposal subnets that combine skipped layers with narrowed retained MLPs; candidates are materialised and validated by measured draft--verify throughput. At inference time PADR probes and routes among the validated pool, while the unchanged full model verifies and commits the final cache.}
\label{fig:pipeline}
\end{figure*}

\method\ separates offline construction from online decoding: it profiles the model for low-risk draft-side computation, searches over skipped layers, retained MLP width, draft horizon and compensation mode, and validates every materialised candidate under the inference-time draft--verify loop (Figure~\ref{fig:pipeline}).

\method\ uses two offline data splits: a calibration set $\mathcal{D}_{\mathrm{cal}}$ that provides hidden-state and activation statistics without gradient updates, and a held-out validation set $\mathcal{D}_{\mathrm{val}}$ used only for speculative-decoding measurements. A candidate draft subnet is $S=(\mathcal{K},\boldsymbol{\rho},\gamma,c)$, where $\mathcal{K}$ is the skipped-layer set, $\boldsymbol{\rho}$ the retained-layer MLP keep ratios, $\gamma$ the draft horizon, and $c$ whether draft-side compensation is enabled. The full model is never changed; retained draft blocks keep attention intact, and only their MLP width may be sliced.

\paragraph{Layer influence and cost.}
Following ShortGPT \cite{men2024shortgpt}, we score layer $\ell$ by the similarity between its input and output hidden states, with $h_{\ell}$ and $h_{\ell+1}$ the flattened activations collected over calibration prompts:
\begin{equation}
\mathrm{BI}_{\ell} = 1 - \cos(h_{\ell}, h_{\ell+1}).
\end{equation}
Low BI means the layer changes the representation only slightly and is a plausible skip; BI is only a safety prior. We also measure per-layer attention and MLP latency on the target hardware, so the search receives both a removal-risk and a wall-clock cost signal.

BI alone would suffice if every skipped block cost the same, but attention and MLP blocks differ substantially in measured latency, so two layers with equal influence can differ markedly in what skipping them buys; the cost signal is what lets the search spend its skip budget where it pays.

\paragraph{MLP sensitivity.}
BI says which blocks may be skipped, not which channels inside a retained MLP are redundant. After provisional skeletons are formed, we replay calibration prompts through the layer-shortened drafters and hook each retained MLP before its down-projection. Channels are ranked by the output distortion their removal causes, because what matters downstream is not standalone prediction accuracy but whether the verifier still accepts the drafted tokens: if the MLP output barely moves, the hidden state handed to the verifier stays close to the one the full model would produce. This motivates an $\ell_2$ criterion on the layer output rather than a magnitude or activation-variance heuristic.

We remove rows of the MLP weights and modify the remaining rows to compensate the loss.
Specifically, $k$ rows of the original weight matrix $W$ are pruned, with row indexes $p_j, \forall j \in [k]$, and the updates on $W$ are written $\delta  W$. We minimise the layer output loss after pruning measured with the $\ell_2$ norm,
\begin{align} \label{eq:new_problem}
\min_{\delta \bm W} \ \ & ~~~~ \mathcal{L}(\delta \bm W)  =   \|  \bm a
 ( \bm W + \delta \bm W) - \bm a \bm W   \|_2^2 =  \| \bm a \delta  \bm W  \|_2^2 , \notag  \\
\text{s.t.} \ \
& ~~~~ \bm e_{p_j}^\top  \delta  \bm W + \bm W [{p_j,:}] =  0,  \quad \text{for } j = 1, 2, \dots, k.
\end{align}
where $\bm W [{p_j,:}]$ denotes the $p_j^{th}$ row of $W$, and $  e_{p_{j}}^\top \delta W$  selects the $p_{j}^{th}$ row of $ \delta  W$ with $ e_{p_{j}} \in  \mathbb R^{D\times 1}$  a one-hot vector  (the $p_j^{th}$ element as 1 and all others as 0).    It can be  further transformed to  the following,
\begin{align} \label{eq:vec:problem}
\min_{\delta W} \ \ &~~~~ \mathcal{L}(\delta W)  =   \| X  \delta W   \|_2^2 ,   \notag  \\
\text{s.t.} \ \  &~~~~  M_p^\top \delta  W  + W_{p} = 0 ,
\end{align}
where  $M_p \in \mathbb R^{D\times k}$  concatenates all $e_{p_{j}}$, i.e.,  $  M_p [{:,j}] = e_{p_{i}}, \forall j \in [k]$, and  $W_{p} = M_p^\top W $ collects the pruned rows.

\begin{theorem} \label{thm:optimal_weight}
The minimal loss in Equation~\eqref{eq:vec:problem}   can be expressed as
\begin{align}  \label{eq:optimal_loss}
L^* =  \frac{1}{2}  \sum_i   \{ W^\top   M_p ( M_p^\top   (2  X^\top  X )^{-1}  M_p )^{-1}   M_p^\top  W \} [{i,i}],
\end{align}

\end{theorem}
We show the detailed proof in the supplementary material.

Equation~\eqref{eq:optimal_loss} says the residual left by removing a set of rows is governed by how those rows are correlated through the input second moment $(2X^\top X)^{-1}$: rows that are cheap to reconstruct from the remaining ones incur little loss. It scores a \emph{given} row set exactly but offers no way to search over sets, and enumerating all $\binom{d_{\mathrm{ff}}}{k}$ subsets is intractable. We therefore drop the off-diagonal coupling in Equation~\eqref{eq:optimal_loss} and evaluate a single removed row,
\begin{align}  \label{eq:optimal_loss_sim}
s_j =      \frac{ \sum_i  (W[j,i])^2   }{ (2  X^\top  X )^{-1}[j,j] }
\end{align}
which is the loss incurred when row $j$ alone is removed; the numerator rewards small weight mass and the denominator penalises rows whose direction is poorly covered by the calibration distribution. Since the proxy ignores interactions among simultaneously removed rows, we treat $s_j$ as a ranking prior rather than a final rule, and the search of \S\ref{sec:search} may trade ranking order against measured acceptance. For keep ratio $\rho_\ell$, the retained set $\mathcal{J}_{\ell}$ keeps the top $\lceil \rho_\ell d_{\mathrm{ff}}\rceil$ channels under $s_{j}$.

\paragraph{Compensation as an optional attribute.}
Equations~\eqref{eq:new_problem}--\eqref{eq:optimal_loss_sim} characterise the loss induced by removing MLP rows and give the score $s_j$ used to select $\mathcal{J}_\ell$; the deployed compensation is a closed-form correction of the pruned MLP output, not an update of the target weights. For each retained layer $\ell$ and width map $r$ we collect on $\mathcal{D}_{\mathrm{cal}}$ two sufficient statistics, $u_{\ell,r}=\langle r_{\ell,r}, b_{\ell,r}\rangle$ and $v_{\ell,r}=\|b_{\ell,r}\|^2$, where $b_{\ell,r}$ is the bias induced by the removed channels, and rescale by
\begin{equation}
\alpha_{\ell,r}=\mathrm{clip}_{[0,2]}\!\left(\frac{u_{\ell,r}}{v_{\ell,r}+\epsilon}\right),\qquad \epsilon=10^{-8},
\label{eq:comp}
\end{equation}
the one-dimensional minimiser of the same $\ell_2$ residual, clipped to a bounded interval. The statistics, the clipping interval and the width maps are fixed by a pre-registered protocol, and the scale table and per-layer bias tensors are hashed into the offline artifact, so a candidate is reproducible from its stored specification alone. At construction time a binary flag and a per-layer scale map are passed to the MLP slicer, which populates the corrected bias into the materialised MLP. The correction applies \emph{only} inside draft subnets; the verifier is never modified. Whether it is used at all is a binary gene $c\in\{0,1\}$ promoted only when held-out validation improves proposal quality. Its benefit is bounded by construction, and \S\ref{sec:ablation} shows it usually moves speedup within run-to-run noise; we keep it for completeness and report it honestly as a validation-selected option rather than as a source of acceleration.

\subsection{Joint Subnet Search and Materialization}\label{sec:search}
The profiling signals define a constrained evolutionary search space over four coupled decisions: the skipped-layer set, the MLP keep ratio of each retained layer, the draft horizon, and the compensation strength. For each dataset, Bi-SSD seeds the population from complementary heuristics: low-BI layers that are likely safe to skip, high-latency layers with large acceleration potential, depth-balanced patterns that avoid collapsing a local block, and MLP budgets allocated by channel sensitivity. Each generation keeps the top survivors and mutates them locally---adding, removing or swapping skipped layers, perturbing keep ratios, adjusting the horizon, or changing the compensation strength---while invalid genomes are repaired by enforcing skip-count limits, local-window constraints, bucket coverage, and minimum-pruning requirements.

Because materialisation is the expensive step, the population stays small and mutations are local; the four seeding heuristics already cover the coupled decisions, so diversity is bought cheaply rather than by a large population.

\paragraph{A verifier-aligned search objective.}
The fitness is deliberately not a standalone quality metric. Whereas conventional pruning minimises perplexity or reconstruction error, Bi-SSD scores a candidate by the draft--verify loop it induces: token acceptance rate, accepted tokens per verification round (APR), draft-side latency, and end-to-end speedup, all measured on held-out prompts. This is what ``verifier-aligned'' means operationally: a subnet that is objectively worse as a language model may still win if the unchanged verifier accepts its proposals at a higher rate per unit time, and a lower-perplexity subnet may be rejected if its proposals are discarded. Promotion is thus decided by measured acceptance and latency, not by a reconstruction score, and \S\ref{sec:ablation} reports what each remaining component contributes.

The search only prioritises materialisation; promotion always requires held-out draft--verify validation, in which each candidate is instantiated and measured under the inference loop. Survivors are then assigned the three routing roles of \S\ref{sec:padr}, so prompt-level difficulty variation is absorbed by routing rather than by one static subnet.

\paragraph{Materializing MLP-pruned candidates.}\label{sec:materialize}
To cut wall-clock latency we slice MLP projection matrices by the preserved channel set \(\mathcal{J}_{\ell}\) instead of applying binary masks. The gate projection is sliced on its output channel dimension, \(W_{\mathrm{gate}}^{(\ell)} \leftarrow W_{\mathrm{gate}}^{(\ell)}[\mathcal{J}_{\ell}, :]\), which removes activations of pruned intermediate channels and shrinks the tensor from \(d_{\mathrm{ff}} \times d_{\mathrm{model}}\) to \(|\mathcal{J}_{\ell}| \times d_{\mathrm{model}}\).
Likewise \(W_{\mathrm{up}}^{(\ell)} \leftarrow W_{\mathrm{up}}^{(\ell)}[\mathcal{J}_{\ell}, :]\) and \(W_{\mathrm{down}}^{(\ell)} \leftarrow W_{\mathrm{down}}^{(\ell)}[:, \mathcal{J}_{\ell}]\), so the residual hidden dimension is unchanged while the intermediate dimension becomes \(|\mathcal{J}_{\ell}|\).

\subsection{Validation and Probe-Aware Dynamic Routing}\label{sec:padr}
The first half of this subsection is offline and the second half online.
Offline, each instantiated candidate is evaluated on $\mathcal{D}_{\mathrm{val}}$ under the inference-time draft-verify loop, and the stage quantifies the trade-off among speedup, token acceptance, APR, draft cost and mismatch risk to select a diverse top-$K$ pool rather than simply ranking by raw speedup.
From that pool Bi-SSD defines three roles.
The \textit{safe} subnet targets high acceptance and low mismatch risk, for hard prompts where aggressive drafts are frequently rejected; the \textit{medium} subnet balances acceptance and latency and is the default probing route; the \textit{aggressive} subnet favours a longer per-round draft for higher speedup, for easy prompts where the verifier reliably agrees.
The three roles address a key limitation of static single-subnet SSD: a conservative subnet wastes acceleration on easy prompts, an aggressive one incurs verification overhead on hard inputs. The pool stores only specifications, pruning masks and precomputed compensation vectors---no draft copies or replicated weights---so its memory cost is decoupled from the verifier's size, and all committed tokens and KV-cache states still originate from the unmodified target model.

\paragraph{Online routing: state, signals and cost.}
PADR is the only place where \method\ makes a per-request decision, and everything it needs is free: the accepted-prefix length, the running acceptance rate, and the verifier's top-1--top-2 logit margin are produced by the verification pass that would have run anyway, so the controller launches no extra forward pass and never inspects draft logits.
Its per-round work is a fixed number of scalar comparisons and counter updates---microseconds against a forward pass that costs milliseconds---executed on the host between rounds, so it neither enters the batched GPU work nor perturbs the kernel sequence. State is per request and $O(1)$, and nothing is shared across requests, so batching and caching are unaffected.

Fallback events, where the verifier rejects an entire draft, are counted separately from ordinary partial acceptance: a fallback spends a full verification pass and returns no token, so the controller treats it as stronger evidence of prompt hardness than a short accepted prefix, and the low-confidence patience counter reacts to it first.

A switch takes effect at the next draft, never inside an unverified segment, so a round always costs $T_{\mathrm{draft}}(S_s) + T_{\mathrm{verify}}$ with $s$ the role in force: routing changes \emph{which} draft cost is paid, never adds to it. The one asymmetry is the medium probe that opens a segment, where a slightly conservative draft is paid to estimate prompt hardness; this is why the minimum residence $M$ is a fixed hyperparameter rather than an adaptive quantity.

\paragraph{What the online stage contributes.}
Routing adds no work, so its effect shows up only in which subnet the rounds use. \S\ref{sec:routing_profile} measures exactly this: with one fixed threshold set, the aggressive share spans $24.6$--$74.1\%$ of rounds across cells, and the same checkpoint shifts from $36.7\%$ on XSum to $58.6\%$ on GSM8K, so the role is chosen from the probe rather than fixed per dataset.
The paired ablation of \S\ref{sec:ablation} accordingly moves mean speedup by at most $0.05\times$ when routing is off, which is expected: a paired switch prices routing at its marginal value given a pool that exists to be selected from.
The claim we defend is therefore narrow and testable---the online stage does not accelerate individual forward passes, it stops one static subnet from being applied to prompts of different hardness, at a cost below the resolution of our timing.

\paragraph{Routing rule.}
Adaptive decoders that react to single rejected tokens switch too often, which destabilises acceptance and average speedup~\cite{xia2025swift,cha2026knapspec,zarch2025del}. We therefore cast PADR as a finite-state controller over the three validated roles: each segment opens with the medium probe to assess prompt hardness, and a move to the aggressive or safe role requires confidence accumulated over several rounds, triggered by accepted-prefix length, verifier logit margin, and running acceptance rate. Switching is forbidden inside an unverified draft segment, which suppresses jitter and stabilises end-to-end speedup.

Algorithm~\ref{alg:padr} states the controller; all hyperparameters are fixed before evaluation and shared by every cell of Table~\ref{tab:main_results}, with no per-dataset tuning: acceptance floor $\alpha_{\text{floor}}=0.85$, logit-margin gates $\{0.0,0.03\}$, upgrade streak $3$, low-confidence patience $2$, minimum rounds per state $6$, switch cooldown $3$ rounds, and prompt-length buckets $\{384,512\}$ tokens.

\begin{algorithm}[t]
\caption{Probe-Aware Dynamic Routing (PADR)}\label{alg:padr}
\small
\begin{algorithmic}[1]
\Require validated pool $\{\mathcal{S}_{\text{safe}},\mathcal{S}_{\text{med}},\mathcal{S}_{\text{agg}}\}$; $\alpha_{\text{floor}}$, margin gates $\{m_0,m_1\}$, streak $U$, patience $P$, min-rounds $M$, cooldown $C$
\State $s \gets \textsc{Med}$; \Comment{segment opens with a medium probe}
\For{each verification round $t = 1,2,\dots$}
    \State draft $\gamma_t$ tokens with $\mathcal{S}_{s}$; verify with the full model
    \State update running acceptance $\bar{a}$, margin $m_t$, accepted length $\ell_t$
    \If{rounds in $s$ $\ge M$ \textbf{and} cooldown expired}
        \If{$\bar{a} \ge \alpha_{\text{floor}}$ \textbf{and} $m_t \ge m_1$ \textbf{and} high-confidence streak $\ge U$}
            \State $s \gets \min(s{+}1,\ \textsc{Agg})$
        \ElsIf{($\bar{a} < \alpha_{\text{floor}}$ \textbf{or} $m_t < m_0$) \textbf{and} low-confidence streak $\ge P$}
            \State $s \gets \max(s{-}1,\ \textsc{Safe})$
        \EndIf
    \EndIf
    \State reset cooldown if $s$ changed \Comment{never switched inside an unverified segment}
\EndFor
\end{algorithmic}
\end{algorithm}


\begin{figure}[t]
\centering
\includegraphics[width=\columnwidth]{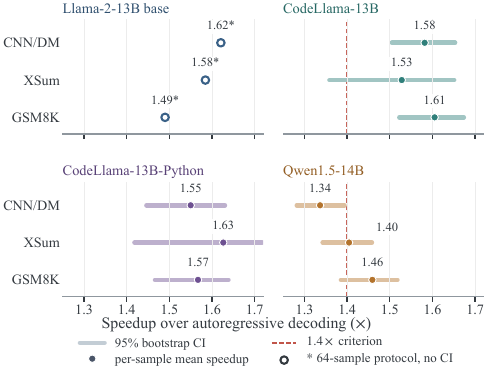}
\caption{\textbf{Per-cell speedup with sampling uncertainty.} Dots are the
per-sample mean speedups of the twelve cells in Table~\ref{tab:main_results};
bars are $95\%$ bootstrap intervals obtained by resampling the per-sample
speedup distribution in log space; the dashed line is the $1.4\times$ criterion.
Hollow markers denote cells evaluated with the 64-sample protocol, for which
point estimates only are reported.}
\label{fig:speedup_ci}
\end{figure}

\begin{table*}[t!]
\centering
\small
\setlength{\tabcolsep}{4.2pt}
\arrayrulecolor{tableline}
\renewcommand{\arraystretch}{1.08}
\resizebox{\textwidth}{!}{%
\begin{tabular}{llcccccc}
\toprule
\multirow{2}{*}{Model} & \multirow{2}{*}{Method} & \multicolumn{2}{c}{CNN/DM} & \multicolumn{2}{c}{GSM8K} & \multicolumn{2}{c}{XSum} \\
\cmidrule(lr){3-4}\cmidrule(lr){5-6}\cmidrule(lr){7-8}
 & & Speedup $\uparrow$ & Acceptance $\uparrow$ & Speedup $\uparrow$ & Acceptance $\uparrow$ & Speedup $\uparrow$ & Acceptance $\uparrow$ \\
\midrule
& Autoregressive & $1.00\times$ & -- & $1.00\times$ & -- & $1.00\times$ & -- \\
& Draft\&Verify & $1.12\times$ & 92.10\% & $1.09\times$ & 86.30\% & $1.21\times$ & 91.80\% \\
& KnapSpec  & $1.18\times$ & 93.40\% & $1.13\times$ & 87.90\% & $1.29\times$ & 93.50\% \\
& SWIFT & $1.37\times$ & 95.92\% & $1.36\times$ & 98.62\% & $1.36\times$ & 95.31\% \\
\rowcolor{tableours}
\cellcolor{white}\multirow{-5}{*}{LLaMA-2-13B} & \textbf{\method\ (Ours)} & $\mathbf{1.61\times}$ & 93.45\% & $\mathbf{1.50\times}$ & 88.25\% & $\mathbf{1.57\times}$ & 92.15\% \\
\midrule
& Autoregressive & $1.00\times$ & -- & $1.00\times$ & -- & $1.00\times$ & -- \\
& Draft\&Verify & $1.21\times$ & 91.50\% & $1.09\times$ & 90.70\% & $1.07\times$ & 93.20\% \\
& KnapSpec & $1.23\times$ & 93.20\% & $1.16\times$ & 92.00\% & $1.12\times$ & 95.80\% \\
& SWIFT & $1.18\times$ & 92.70\% & $1.14\times$ & 93.50\% & $1.16\times$ & 91.05\%  \\
\rowcolor{tableours}
\cellcolor{white}\multirow{-5}{*}{CodeLlama-13B} & \textbf{\method\ (Ours)} & $\mathbf{1.59\times}$ & 94.20\% & $\mathbf{1.62\times}$ & 95.40\% & $\mathbf{1.54\times}$ & 94.70\% \\
\midrule
& Autoregressive & $1.00\times$ & -- & $1.00\times$ & -- & $1.00\times$ & -- \\
& Draft\&Verify & $1.06\times$ & 91.50\% & $1.19\times$ & 87.80\% & $1.07\times$ & 93.20\% \\
& KnapSpec & $1.12\times$ & 93.20\% & $1.00\times$ & 92.00\% & $1.24\times$ & 91.20\% \\
& SWIFT & $1.13\times$ & 92.70\% & $1.27\times$ & 93.50\% & $1.25\times$ & 91.50\%  \\
\rowcolor{tableours}
\cellcolor{white}\multirow{-5}{*}{CodeLlama-13B-Python} & \textbf{\method\ (Ours)} & $\mathbf{1.56\times}$ & 94.01\% & $\mathbf{1.58\times}$ & 95.10\% & $\mathbf{1.64\times}$ & 94.80\% \\
\midrule
& Autoregressive & $1.00\times$ & -- & $1.00\times$ & -- & $1.00\times$ & -- \\
& Draft\&Verify& $1.05\times$ & 89.10\% & $1.17\times$ & 89.70\% & $1.04\times$ & 92.10\% \\
& KnapSpec & $1.01\times$ & 90.10\% & $1.15\times$ & 89.00\% & $1.20\times$ & 92.60\% \\
& SWIFT & $1.10\times$ & 92.07\% & $1.14\times$ & 91.40\% & $1.26\times$ & 91.50\%  \\
\rowcolor{tableours}
\cellcolor{white}\multirow{-5}{*}{Qwen1.5-14B} & \textbf{\method\ (Ours)} & $\mathbf{1.34\times}$ & 93.80\% & $\mathbf{1.47\times}$ & 94.90\% & $\mathbf{1.41\times}$ & 94.30\% \\
\bottomrule
\end{tabular}}
\caption{\textbf{Main comparison on LLaMA and Qwen.} Wall-clock speedup and token acceptance; autoregressive decoding is the $1.000\times$ baseline. Draft \& Verify, KnapSpec and SWIFT rows are quoted from the respective papers and were not re-run here: their hardware, batch size, generation length and decoding flags may differ from our A6000 / 512-token / greedy setting, so cross-row gaps are indicative rather than controlled. Autoregressive and \method\ rows are measured on the same machine and are directly comparable.}\label{tab:main_results}

\arrayrulecolor{black}
\end{table*}

\section{Experiments}
\subsection{Experimental Setup}
\paragraph{Models and datasets.}
We evaluate four 13B-class models: LLaMA-2-13B~\cite{touvron2023llama},
CodeLlama-13B, CodeLlama-13B-Python, and Qwen1.5-14B.
  Summarisation uses
CNN/Daily Mail~\cite{nallapati2016cnn} and XSum~\cite{narayan2018xsum};
reasoning uses GSM8K~\cite{cobbe2021gsm8k}. All timings use greedy FP16
decoding on one A6000 48G with 512 generated tokens and a frozen sample subset
per dataset.

\paragraph{Metrics.}
We report the per-sample mean speedup
$S=\frac{1}{N}\sum_{i=1}^{N}T_{\mathrm{AR},i}/T_{\mathrm{SSD},i}$, where
$T_{\mathrm{AR},i}$ and $T_{\mathrm{SSD},i}$ are the wall-clock times of
autoregressive and speculative decoding on sample $i$; the time-weighted ratio
$\sum_i T_{\mathrm{AR},i}/\sum_i T_{\mathrm{SSD},i}$ is reported in the
supplementary material as a robustness check. The three-dataset mean is an
unweighted average of cells, not a pooled estimate. Token acceptance is the
fraction of drafted tokens committed by the verifier, and APR is reported
alongside it.
Each dataset contributes XXX prompts, drawn once with seed 42 and shared by
every checkpoint and every method; every prompt is decoded for 512 tokens under
greedy sampling at batch size 1. Re-run baselines use the same prompts, horizon,
precision and engine as \method; quoted baselines are marked in
Table~\ref{tab:main_results}.

Because verification is exact and decoding is greedy, the committed sequence
under \method\ must coincide with the autoregressive one. We check this rather
than assume it: for every checkpoint and prompt the two sequences are compared
and found identical, so the speedups of
Table~\ref{tab:main_results} hold at identical output and the comparison is not
one of quality against speed.

\subsection{Main Results}
Table~\ref{tab:main_results} summarises the comparison. All four groups clear $1.4\times$ on at least two of the three datasets, and the
three-dataset mean is $1.56$, $1.58$, $1.59$ and $1.41\times$ respectively;
bootstrap intervals are in the supplementary material.

The only cell below $1.4\times$ is Qwen1.5-14B on CNN/DM, where draft acceptance is lowest; we report it as measured rather than tune the threshold until every cell clears the criterion.

\paragraph{Relation to independent drafters.}
Medusa~\cite{cai2024medusa} and EAGLE~\cite{li2024eagle} train additional heads
or a dedicated drafter and remain the strongest family when such training is
affordable. We do not re-implement them and make no claim of beating them on
their own terms; what we can support is a comparison against self-speculative
baselines that keep a single checkpoint. The families are complementary: an
independent drafter lowers the cost of proposals, whereas Bi-SSD lowers the cost
of proposals \emph{inside} the deployed checkpoint, the relevant regime when a
drafter cannot be trained, shipped, or kept in sync with the target.

Combining a distilled drafter with bi-grained narrowing of that same drafter, and running PADR over both, is the natural extension and one we leave open.

\subsection{Component Ablation}\label{sec:ablation}

\begin{figure}[t]
\centering
\includegraphics[width=\columnwidth]{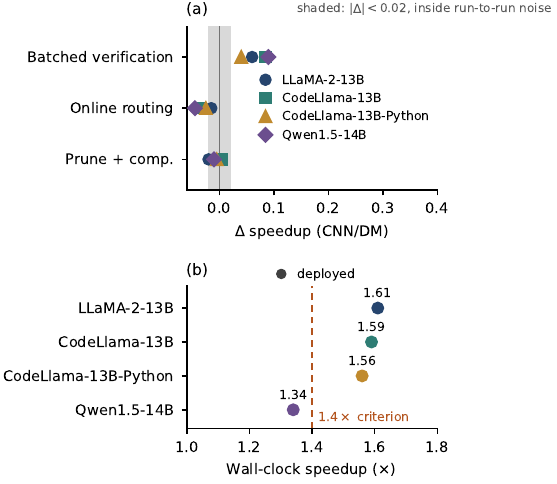}
\caption{\textbf{Component ablation, paired on/off.} (a) Change in speedup when
each component is switched off, one marker per checkpoint, on CNN/DM; the shaded
band is the $\pm 0.02$ run-to-run noise level. (b) Absolute speedup of the
deployed configuration on CNN/DM against the $1.4\times$ criterion (dashed);
marker colours match panel~(a).}
\label{fig:ablation}

\end{figure}

Figure~\ref{fig:ablation}(a) switches off one component at a time against the
same CNN/DM baseline. The batched verification path (all drafted positions of a
round scored in one forward pass) is the only toggle with a clear positive
effect, and its gain is consistent but limited. Pruning with compensation stays
inside the $\pm 0.02$ run-to-run noise band on every model, and switching routing
off moves speedup by at most $0.05\times$---expected rather than contradictory,
since routing selects among a pool of validated subnets and disabling it removes
the object it chooses from rather than the cost of any single subnet.

A paired switch prices a component at its marginal value given the rest of the
system, so a component whose role is to make the others affordable necessarily
reads close to zero.

Table~\ref{tab:main_results} reports the joint configuration, whose margin over
depth-only self-drafting cannot be attributed to one toggle because the toggles
interact: narrowing the MLPs is what makes a multi-subnet pool affordable, and
the pool is what routing selects from. Panel~(b) places the deployed
configuration against the $1.4\times$ criterion, so the gain is read against the
operating threshold rather than against the baseline alone.

\raggedbottom
\subsection{Dynamic Routing Profile}\label{sec:routing_profile}

\begin{figure}[t]
\centering
\includegraphics
{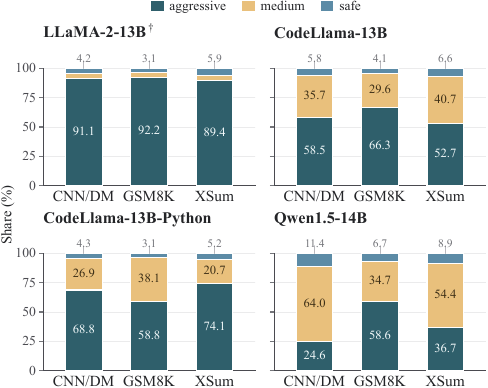}
\caption{\textbf{PADR route allocation across verification rounds.} Safe, medium, and aggressive denote the roles selected from the validated pool.}
\label{fig:route_allocation}
\end{figure}

Figure~\ref{fig:route_allocation} reports the share of verification rounds each
cell spends in each role. In the nine PADR cells the aggressive share spans
$24.6$--$74.1\%$ and follows the measured speedup: Qwen1.5-14B on CNN/DM is the
most conservative cell and the only one below $1.4\times$, whereas
CodeLlama-13B-Python on XSum is the most aggressive. The tier is not a
per-dataset constant: the same Qwen1.5-14B checkpoint spends $58.6\%$ of its
rounds in aggressive on GSM8K but $36.7\%$ on XSum, so the role is chosen online
from the probe rather than fixed by the dataset.

Because the aggressive share tracks measured speedup rather than dataset
identity, one fixed threshold set produces this ordering on three different
benchmarks, which is the behaviour expected if the probe reads prompt hardness
rather than memorising a dataset prior.

\section{Conclusion}
We introduce \method, a training-free framework that raises LLM inference
throughput by constructing verifier-aligned routing subnets inside the unmodified
target model. It removes draft-side computation at block and MLP-channel
granularity, materialises every candidate so that the search scores real speed,
and routes among the validated survivors under exact full-model verification,
preserving the original output distribution without training or an independent
drafter.
\paragraph{Limitations and future work.}
All evaluations are on A6000; whether the profiling signals and role structure
transfer to much deeper models, and to tensor-parallel deployments where
per-layer collectives rather than arithmetic dominate, is untested. Extending the
granularity to attention-head width, letting the search co-optimise the
verifier's batching and scheduling, and applying the same narrowing to
vision-language decoders are the natural next steps.

\section*{LLM Usage Statement}
The authors used LLM-based assistants (ChatGPT and Claude) in two ways.
First, the manuscript text was edited with them for grammar, clarity and
conciseness; no technical claim, number or conclusion originated from them, and
every edited passage was checked against the authors' own draft.
Second, parts of the data-preprocessing and evaluation scripts were drafted and
debugged with their assistance, under the authors' supervision and testing.
LLMs were not used to generate research ideas, the method design, figures,
experimental results, or the literature review; all cited works were located and
verified by the authors. The authors take full responsibility for the content of
this paper.

\bibliographystyle{IEEEtran}
\bibliography{ref}

@String{Computer = "{IEEE} Computer" }

@String{Springer = "Springer-Verlag" }

@inproceedings{brown2020language,
  title     = {Language Models are Few-Shot Learners},
  author    = {Brown, Tom B. and Mann, Benjamin and Ryder, Nick and Subbiah, Melanie and Kaplan, Jared and Dhariwal, Prafulla and others},
  booktitle = {Advances in Neural Information Processing Systems (NeurIPS)},
  year      = {2020}
}

@article{touvron2023llama,
  title   = {Llama 2: Open Foundation and Fine-Tuned Chat Models},
  author  = {Touvron, Hugo and Martin, Louis and Stone, Kevin and Albert, Peter and Almahairi, Amjad and others},
  journal = {arXiv preprint arXiv:2307.09288},
  year    = {2023}
}

@inproceedings{leviathan2023specdec,
  title     = {Fast Inference from Transformers via Speculative Decoding},
  author    = {Leviathan, Yaniv and Kalman, Matan and Matias, Yossi},
  booktitle = {International Conference on Machine Learning (ICML)},
  year      = {2023}
}

@article{chen2023specsampling,
  title   = {Accelerating Large Language Model Decoding with Speculative Sampling},
  author  = {Chen, Charlie and Borgeaud, Sebastian and Irving, Geoffrey and Lespiau, Jean-Baptiste and Sifre, Laurent and Jumper, John},
  journal = {arXiv preprint arXiv:2302.01318},
  year    = {2023}
}

@inproceedings{miao2024specinfer,
  title     = {{SpecInfer}: Accelerating Large Language Model Serving with Tree-based Speculative Inference and Verification},
  author    = {Miao, Xupeng and Oliaro, Gabriele and Zhang, Zhihao and Cheng, Xinhao and Wang, Zeyu and Wong, Zhengxin and Chen, Zhuoming and Arfeen, Dawit and Abhyankar, Rohan and Jia, Ziyan},
  booktitle = {ACM International Conference on Architectural Support for Programming Languages and Operating Systems (ASPLOS)},
  year      = {2024}
}

@inproceedings{cai2024medusa,
  title     = {Medusa: Simple {LLM} Inference Acceleration Framework with Multiple Decoding Heads},
  author    = {Cai, Tianle and Li, Yuhong and Geng, Zhengyang and Peng, Hongwu and Lee, Jason D. and Chen, Deming and Dao, Tri},
  booktitle = {International Conference on Machine Learning (ICML)},
  year      = {2024}
}

@inproceedings{li2024eagle,
  title     = {{EAGLE}: Speculative Sampling Requires Rethinking Feature Uncertainty},
  author    = {Li, Yuhui and Wei, Fangyun and Zhang, Chao and Zhang, Hongyang},
  booktitle = {International Conference on Machine Learning (ICML)},
  year      = {2024}
}

@inproceedings{zhang2024draftverify,
  title     = {Draft \& Verify: Lossless Large Language Model Acceleration via Self-Speculative Decoding},
  author    = {Zhang, Jun and Wang, Jue and Wang, Huan and Xia, Xiaozhe and Wang, Lidan and Li, Yuji and Xiong, Deyi and Tu, Zhaopeng},
  booktitle = {Proceedings of the Annual Meeting of the Association for Computational Linguistics (ACL)},
  year      = {2024}
}

@inproceedings{elhoushi2024layerskip,
  title     = {{LayerSkip}: Enabling Early Exit Inference and Self-Speculative Decoding},
  author    = {Elhoushi, Mostafa and Shrivastava, Akshat and Liskovich, Diana and Hosmer, Basil and Wasti, Bram and Lai, Liangzhen and Mahmoud, Anas and Acun, Bilge and Agarwal, Saurabh and Roman, Ahmed and Aly, Ahmed and Edunov, Sergey and Wu, Carole-Jean},
  booktitle = {Proceedings of the Annual Meeting of the Association for Computational Linguistics (ACL)},
  year      = {2024}
}

@inproceedings{liu2024kangaroo,
  title     = {Kangaroo: Lossless Self-Speculative Decoding via Double Early Exiting},
  author    = {Liu, Fangcheng and Tang, Yehui and Liu, Zhenhua and Ni, Yunsheng and Han, Kai and Wang, Yunhe},
  booktitle = {Advances in Neural Information Processing Systems (NeurIPS)},
  year      = {2024}
}

@inproceedings{xia2025swift,
  title     = {{SWIFT}: On-the-Fly Self-Speculative Decoding for {LLM} Inference Acceleration},
  author    = {Xia, Heming and Li, Yongqi and Zhang, Jun and Du, Cunxiao and Li, Wenjie},
  booktitle = {International Conference on Learning Representations (ICLR)},
  year      = {2025}
}

@inproceedings{cha2026knapspec,
  title     = {{KnapSpec}: Self-Speculative Decoding via Adaptive Layer Selection as a Knapsack Problem},
  author    = {Cha, Seongjin and Kim, Gyuwan and Han, Dongsu and Yang, Tao and Han, Insu},
  booktitle = {International Conference on Machine Learning (ICML)},
  series    = {Proceedings of Machine Learning Research},
  volume    = {306},
  pages     = {12280--12293},
  year      = {2026}
}

@inproceedings{chen2025clasp,
  title     = {{CLaSp}: In-Context Layer Skip for Self-Speculative Decoding},
  author    = {Chen, Longze and Shan, Renke and Wang, Huiming and Wang, Lu and Liu, Ziqiang and Luo, Run and Wang, Jiawei and Alinejad-Rokny, Hamid and Yang, Min},
  booktitle = {Proceedings of the Annual Meeting of the Association for Computational Linguistics (ACL)},
  pages     = {31608--31618},
  year      = {2025}
}

@inproceedings{metel2024admg,
  title     = {Draft on the Fly: Adaptive Self-Speculative Decoding using Cosine Similarity},
  author    = {Metel, Michael R. and Lu, Peng and Chen, Boxing and Rezagholizadeh, Mehdi and Kobyzev, Ivan},
  booktitle = {Findings of the Association for Computational Linguistics: EMNLP},
  pages     = {2267--2272},
  year      = {2024}
}

@inproceedings{fu2024lookahead,
  title     = {Break the Sequential Dependency of {LLM} Inference Using Lookahead Decoding},
  author    = {Fu, Yichao and Bailis, Peter and Stoica, Ion and Zhang, Hao},
  booktitle = {International Conference on Machine Learning (ICML)},
  year      = {2024}
}

@inproceedings{zarch2025del,
  title     = {{DEL}: Context-Aware Dynamic Exit Layer for Efficient Self-Speculative Decoding},
  author    = {Zarch, Hossein Entezari and Gao, Lei and Jiang, Chaoyi and Annavaram, Murali},
  booktitle = {Conference on Language Modeling (COLM)},
  year      = {2025}
}

@article{men2024shortgpt,
  title   = {{ShortGPT}: Layers in Large Language Models are More Redundant Than You Expect},
  author  = {Men, Xin and Lin, Mingyu and Ding, Tianyu and Zhang, Mingxuan and Wang, Yipeng and Li, Yufei and Wang, Han and Wang, Jianyuan},
  journal = {arXiv preprint arXiv:2403.03853},
  year    = {2024}
}

@inproceedings{frantar2023sparsegpt,
  title     = {{SparseGPT}: Massive Language Models Can Be Accurately Pruned in One-Shot},
  author    = {Frantar, Elias and Ashkboos, Saleh and Hoefler, Torsten and Alistarh, Dan},
  booktitle = {International Conference on Machine Learning (ICML)},
  year      = {2023}
}

@inproceedings{sun2024wanda,
  title     = {A Simple and Effective Pruning Approach for Large Language Models},
  author    = {Sun, Mingjie and Liu, Zhuang and Bair, Anna and Kolter, J. Zico},
  booktitle = {International Conference on Learning Representations (ICLR)},
  year      = {2024}
}

@inproceedings{nallapati2016cnn,
  title     = {Abstractive Text Summarization Using Sequence-to-Sequence {RNNs} and Beyond},
  author    = {Nallapati, Ramesh and Zhou, Bowen and Gulcehre, Caglar and Xiang, Bing},
  booktitle = {Conference on Computational Natural Language Learning (CoNLL)},
  year      = {2016}
}

@inproceedings{narayan2018xsum,
  title     = {Don't Give Me the Details, Just the Summary! Topic-Aware Convolutional Neural Networks for Extreme Summarization},
  author    = {Narayan, Shashi and Cohen, Shay B. and Lapata, Mirella},
  booktitle = {Conference on Empirical Methods in Natural Language Processing (EMNLP)},
  year      = {2018}
}

@article{cobbe2021gsm8k,
  title   = {Training Verifiers to Solve Math Word Problems},
  author  = {Cobbe, Karl and Kosaraju, Vineet and Bavarian, Mohammad and Chen, Mark and Jun, Heewoo and Kaiser, Lukasz and Plappert, Matthias and Tworek, Jerry and Hilton, Jacob and Nakano, Reiichiro and Hesse, Christopher and Schulman, John},
  journal = {arXiv preprint arXiv:2110.14168},
  year    = {2021}
}

@inproceedings{stern2018blockwise,
  title     = {Blockwise Parallel Decoding for Deep Autoregressive Models},
  author    = {Stern, Mitchell and Shazeer, Noam and Uszkoreit, Jakob},
  booktitle = {Advances in Neural Information Processing Systems (NeurIPS)},
  year      = {2018}
}

@article{dou2026superai,
  title={SuperAI: Merging Capabilities Across Heterogeneous Foundation Models},
  author={Dou, Jingtong and Shi, Chuancheng and Wu, Wenhua and Bao, Wei and Shen, Fei and Wang, Zhiyong and Chua, Tat-Seng},
  journal={arXiv preprint arXiv:2610.15322},
  year={2026}
}

@inproceedings{xia2024survey,
  title     = {Unlocking Efficiency in Large Language Model Inference: A Comprehensive Survey of Speculative Decoding},
  author    = {Xia, Heming and Yang, Zhe and Dong, Qingxiu and Wang, Peiyi and Li, Yongqi and Ge, Tao and Liu, Tianyu and Li, Wenjie and Sui, Zhifang},
  booktitle = {Findings of the Association for Computational Linguistics: ACL},
  year      = {2024}
}

@inproceedings{gu2024minillm,
  title     = {{MiniLLM}: Knowledge Distillation of Large Language Models},
  author    = {Gu, Yuxian and Dong, Li and Wei, Furu and Huang, Minlie},
  booktitle = {International Conference on Learning Representations (ICLR)},
  year      = {2024}
}

@inproceedings{li2024eagle2,
  title     = {{EAGLE-2}: Faster Inference of Language Models with Dynamic Draft Trees},
  author    = {Li, Yuhui and Wei, Fangyun and Zhang, Chao and Zhang, Hongyang},
  booktitle = {Conference on Empirical Methods in Natural Language Processing (EMNLP)},
  year      = {2024}
}

@inproceedings{ankner2024hydra,
  title     = {Hydra: Sequentially-Dependent Draft Heads for Medusa Decoding},
  author    = {Ankner, Zachary and Parthasarathy, Rohan and Nrusimha, Aniruddha and Rinard, Christopher and Ragan-Kelley, Jonathan and Brandon, William},
  booktitle = {Conference on Language Modeling (COLM)},
  year      = {2024}
}

@article{shi2026tracerouter,
  title={TraceRouter: robust safety for large foundation models via path-level intervention},
  author={Shi, Chuancheng and Li, Shangze and Lu, Wenjun and Wu, Wenhua and Wang, Cong and Cheng, Zifeng and Shen, Fei and Chua, Tat-Seng},
  journal={arXiv preprint arXiv:2601.21900},
  year={2026}
}

@article{shi2026tracerouter++,
  title={TraceRouter++: Causal Semantic Routing Realignment via Optimal Transport},
  author={Shi, Chuancheng and Li, Shangze and Wu, Wenhua and Chen, Hengzhi and Shen, Fei and Zhuo, Li and Wang, Zhiyong and Chua, Tat-Seng},
  journal={IEEE Transactions on Pattern Analysis and Machine Intelligence},
  year={2026},
  publisher={IEEE}
}

@inproceedings{shi2026orthoeraser,
  title={OrthoEraser: coupled-neuron orthogonal projection for concept erasure},
  author={Shi, Chuancheng and Wu, Wenhua and Shen, Fei and Zhu, Xiaogang and Hu, Kun and Wang, Zhiyong},
  booktitle={European Conference on Computer Vision},
  pages={546--563},
  year={2026},
  organization={Springer}
}

@article{li2026moving,
  title={Moving the Safety Barrier: Dynamic Routing Adaptive Alignment Against White-Box Attacks},
  author={Li, Shangze and Shi, Chuancheng and Xie, Simiao and He, Lingzhi and Ji, Cheng and Cheng, Zifeng and Shen, Fei and Wu, Chao and Chua, Tat-Seng},
  journal={arXiv preprint arXiv:2608.02674},
  year={2026}
}

@article{shi2026correct,
  title={Do correct answers have stable latent knowledge support?},
  author={Shi, Chuancheng and Li, Shangze and Wu, Wenhua and Hu, Kun and Shen, Fei and Wang, Zhiyong and Chua, Tat-Seng},
  journal={arXiv preprint arXiv:2610.15277},
  year={2026}
}

@article{xie2026no,
  title={No Single Neuron of Failure: Distributed Safety Alignment Against White-Box Attacks},
  author={Xie, Simiao and Shi, Chuancheng and Li, Shangze and Wu, Wenhua and Shen, Fei and Zhou, Ying and Wang, Zhiyong and Chua, Tat-Seng},
  journal={arXiv preprint arXiv:2608.01414},
  year={2026}
}

@article{shi2026evaluating,
  title={Evaluating Latent Knowledge Stability in Multimodal Large Language Models},
  author={Shi, Chuancheng and Li, Shangze and Wu, Wenhua and Cheng, Zifeng and Shao, Pengyang and Shen, Fei and Chua, Tat-Seng},
  journal={arXiv preprint arXiv:2611.32566},
  year={2026}
}

@article{shi2025fashionpose,
  title={Fashionpose: Text to pose to relight image generation for personalized fashion visualization},
  author={Shi, Chuancheng and Chen, Yixiang and Lei, Burong and Chen, Jichao},
  journal={arXiv preprint arXiv:2507.13311},
  year={2025}
}

@inproceedings{he2024rest,
  title     = {{REST}: Retrieval-Based Speculative Decoding},
  author    = {He, Zhenyu and Zhong, Zexuan and Cai, Tianle and Lee, Jason and He, Di},
  booktitle = {Proceedings of the North American Chapter of the Association for Computational Linguistics (NAACL)},
  year      = {2024}
}

@inproceedings{zhao2024ouroboros,
  title     = {Ouroboros: Speculative Decoding with Large Model Enhanced Drafting},
  author    = {Zhao, Weilin and Huang, Yuxiang and Han, Xu and Xiao, Chaojun and Zhang, Xinrong and Liu, Zhiyuan and Sun, Maosong},
  booktitle = {Conference on Empirical Methods in Natural Language Processing (EMNLP)},
  year      = {2024}
}

@inproceedings{sun2023spectr,
  title     = {{SpecTr}: Fast Speculative Decoding via Optimal Transport},
  author    = {Sun, Ziteng and Suresh, Ananda Theertha and Ro, Jae Hun and Sidwell, Dean and Yu, Felix and Khisti, Ashish and Yin, Hao and Teerapittayanon, Sathit},
  booktitle = {Advances in Neural Information Processing Systems (NeurIPS)},
  year      = {2023}
}

@inproceedings{kim2023biglittle,
  title     = {Speculative Decoding with Big Little Decoder},
  author    = {Kim, Sehoon and Mangalam, Karttikeya and Moon, Suhong and Malik, Jitendra and Mahoney, Michael W. and Gholami, Amir and Keutzer, Kurt},
  booktitle = {Advances in Neural Information Processing Systems (NeurIPS)},
  year      = {2023}
}

@inproceedings{chen2024cascade,
  title     = {Cascade Speculative Drafting for Even Faster {LLM} Inference},
  author    = {Chen, Ziyi and Wang, Xiaoxuan and Bie, Alex},
  booktitle = {Advances in Neural Information Processing Systems (NeurIPS)},
  year      = {2024}
}

@inproceedings{liu2024online,
  title     = {Online Speculative Decoding},
  author    = {Liu, Xiaoxuan and Hu, Lanxiang and Bailis, Peter and Cheung, Alvin and Deng, Zhijie and Stoica, Ion and Zhang, Hao},
  booktitle = {International Conference on Machine Learning (ICML)},
  year      = {2024}
}

@article{huang2024specdec,
  title   = {{SpecDec++}: Boosting Speculative Decoding via Adaptive Candidate Lengths},
  author  = {Huang, Kaixuan and Sun, Ziteng and Guo, Huajian and Wu, Yuhuai and Qiu, Lili and Zhang, Zhihao},
  journal = {arXiv preprint arXiv:2405.19715},
  year    = {2024}
}

@inproceedings{xin2020deebert,
  title     = {{DeeBERT}: Dynamic Early Exiting for Accelerating {BERT} Inference},
  author    = {Xin, Ji and Tang, Raphael and Lee, Jaejun and Yu, Yaoliang and Lin, Jimmy},
  booktitle = {Proceedings of the Annual Meeting of the Association for Computational Linguistics (ACL)},
  year      = {2020}
}

@inproceedings{schuster2022calm,
  title     = {Confident Adaptive Language Modeling},
  author    = {Schuster, Tal and Fisch, Adam and Gupta, Jai and Dehghani, Mostafa and Bahri, Dara and Tran, Vinh and Tay, Yi and Metzler, Donald},
  booktitle = {Advances in Neural Information Processing Systems (NeurIPS)},
  year      = {2022}
}

@article{corro2023skipdecode,
  title   = {{SkipDecode}: Autoregressive Skip Decoding with Batching and Caching for Efficient {LLM} Inference},
  author  = {Del Corro, Luciano and Del Giorno, Allie and Agarwal, Sahaj and Yu, Bin and Awadallah, Ahmed and Mukherjee, Subhabrata},
  journal = {arXiv preprint arXiv:2307.02628},
  year    = {2023}
}

@inproceedings{han2015learning,
  title     = {Learning both Weights and Connections for Efficient Neural Networks},
  author    = {Han, Song and Pool, Jeff and Tran, John and Dally, William J.},
  booktitle = {Advances in Neural Information Processing Systems (NeurIPS)},
  year      = {2015}
}

@inproceedings{ma2023llmpruner,
  title     = {{LLM-Pruner}: On the Structural Pruning of Large Language Models},
  author    = {Ma, Xinyin and Fang, Gongfan and Wang, Xinchao},
  booktitle = {Advances in Neural Information Processing Systems (NeurIPS)},
  year      = {2023}
}

@inproceedings{an2024fluctuation,
  title     = {Fluctuation-based Adaptive Structured Pruning for Large Language Models},
  author    = {An, Yongqi and Zhao, Xu and Yu, Tao and Tang, Ming and Wang, Jinqiao},
  booktitle = {AAAI Conference on Artificial Intelligence},
  year      = {2024}
}

@inproceedings{ashkboos2024slicegpt,
  title     = {{SliceGPT}: Compress Large Language Models by Deleting Rows and Columns},
  author    = {Ashkboos, Saleh and Croci, Maximilian L. and do Nascimento, Marcelo Gennari and Hoefler, Torsten and Hensman, James},
  booktitle = {International Conference on Learning Representations (ICLR)},
  year      = {2024}
}

@inproceedings{xia2024sheared,
  title     = {Sheared {LLaMA}: Accelerating Language Model Pre-training via Structured Pruning},
  author    = {Xia, Mengzhou and Gao, Tianyu and Zeng, Zhiyuan and Chen, Danqi},
  booktitle = {International Conference on Learning Representations (ICLR)},
  year      = {2024}
}

@inproceedings{frantar2023gptq,
  title     = {{GPTQ}: Accurate Post-Training Quantization for Generative Pre-trained Transformers},
  author    = {Frantar, Elias and Ashkboos, Saleh and Hoefler, Torsten and Alistarh, Dan},
  booktitle = {International Conference on Learning Representations (ICLR)},
  year      = {2023}
}

@inproceedings{xiao2023smoothquant,
  title     = {{SmoothQuant}: Accurate and Efficient Post-Training Quantization for Large Language Models},
  author    = {Xiao, Guangxuan and Lin, Ji and Seznec, Mickael and Wu, Hao and Demouth, Julien and Han, Song},
  booktitle = {International Conference on Machine Learning (ICML)},
  year      = {2023}
}

@inproceedings{lin2024awq,
  title     = {{AWQ}: Activation-aware Weight Quantization for On-Device {LLM} Compression and Acceleration},
  author    = {Lin, Ji and Tang, Jiaming and Tang, Haotian and Yang, Shang and Chen, Wei-Ming and Wang, Wei-Chen and Xiao, Guangxuan and Dang, Xingyu and Gan, Chuang and Han, Song},
  booktitle = {Conference on Machine Learning and Systems (MLSys)},
  year      = {2024}
}

@inproceedings{kwon2023vllm,
  title     = {Efficient Memory Management for Large Language Model Serving with {PagedAttention}},
  author    = {Kwon, Woosuk and Li, Zhuohan and Zhuang, Siyuan and Sheng, Ying and Zheng, Lianmin and Yu, Cody Hao and Gonzalez, Joseph E. and Zhang, Hao and Stoica, Ion},
  booktitle = {ACM Symposium on Operating Systems Principles (SOSP)},
  year      = {2023}
}

@inproceedings{dao2022flashattention,
  title     = {{FlashAttention}: Fast and Memory-Efficient Exact Attention with {IO}-Awareness},
  author    = {Dao, Tri and Fu, Daniel Y. and Ermon, Stefano and Rudra, Atri and R{\'e}, Christopher},
  booktitle = {Advances in Neural Information Processing Systems (NeurIPS)},
  year      = {2022}
}
\end{document}